\pdfoutput=1
\documentclass[pdflatex,sn-nature]{sn-jnl}

\usepackage{graphicx}
\usepackage{multirow}
\usepackage{amsmath,amssymb,amsfonts}
\usepackage{booktabs}
\usepackage{array}
\usepackage[T1]{fontenc}
\usepackage{lmodern}%
\usepackage[utf8]{inputenc}

\newcommand{\CODEURL}{https://github.com/ziakhan1516/RA-HVM}

\newcommand{\dnll}{$\Delta$NLL}
\newcommand{\best}[1]{\textbf{#1}}
\newcommand{\second}[1]{\underline{#1}}

\begin{document}

\title[Region-aware Hilbert-ordered Vision Mamba for radiology report generation]{Region-aware Hilbert-ordered Vision Mamba for radiology report generation}

\author[1]{\fnm{Khan} \sur{Ziaullah}}\email{ziakhan@live.inje.ac.kr}
\author[1]{\fnm{Md Ariful Islam} \sur{Mozumder}}\email{Arif@inje.ac.kr}
\author[1]{\fnm{Rashadul Islam} \sur{Sumon}}\email{sumon39.cst@gmail.com}
\author*[2]{\fnm{Hee-Cheol} \sur{Kim}}\email{heeki@inje.ac.kr}

\affil[1]{\orgdiv{Digital Anti-Aging Healthcare}, \orgname{Inje University}, \orgaddress{\city{Gimhae}, \country{Republic of Korea}}}
\affil*[2]{\orgdiv{Department of AI and Software}, \orgname{Inje University}, \orgaddress{\city{Gimhae}, \country{Republic of Korea}}}

\abstract{Automated radiology report generation can reduce radiologists' workload, but a report is useful only if its findings are supported by the image. Most methods use global image features and often miss small, localized abnormalities. We propose RA-HVM, a framework that uses both global and regional image evidence. A Vision Mamba backbone encodes the image patches in the order of a generalized Hilbert curve, so that neighbouring patches stay close in the sequence and long-range context is modelled at linear cost. A frozen lesion detector provides candidate regions, and a Region Enhancement module models the relations between them. A Q-Former compresses the fused features into a visual prefix for a GPT-2 decoder. On IU X-Ray, MIMIC-CXR and CheXpert Plus, RA-HVM has the best score among the compared methods on most language metrics. Compared with a baseline retrained on the same split, it agrees better with the reference reports on clinical entities and disease labels, with similar CIDEr. An occlusion test with size-matched controls shows that the generated text depends on the image region it describes, most clearly for cardiac abnormalities; the side of the lung is not yet distinguished. We also report run-to-run variance and computational cost.}


\maketitle

\section*{Introduction}\label{sec:intro}

Radiology report generation aims to write a free-text report from a medical image. The report describes the anatomy, the abnormal findings and the diagnostic impression. The task is important because radiologists read a large number of studies under a heavy workload \cite{I1,I2,I3}. Recent medical vision--language models write fluent reports, but the reports are often incomplete or factually wrong. This happens most often when a small, localized abnormality is missed or when the text is only weakly linked to the image \cite{I4,I5}.

Most methods use an encoder--decoder design: a vision encoder extracts image features and a language decoder writes the report \cite{I5,chen2021}. This design has three limitations. First, global image features can hide small but important findings such as focal opacities, nodules, pleural abnormalities or device-related changes. Second, region-guided methods improve local grounding, but they usually need extra supervision such as bounding boxes, disease tags or observation plans \cite{tanida2023interactive,you2021aligntransformer,PPKED,hou2023organ}. Third, the cost of Transformer encoders grows quadratically with the number of visual tokens.

State-space models such as Mamba have a cost that is linear in the sequence length \cite{gu2023mamba,zhu2024vision}, and a Mamba backbone can be pre-trained autoregressively on image patches \cite{autoRegressive,wang2025cxpmrg}. Existing methods scan the patches in raster order. However, a one-directional state-space model keeps a summary of a contiguous window of the sequence, and in raster order this window is a horizontal strip across the image. A finding on a radiograph usually covers a small area of the lung or the mediastinum, so a compact window is a better match.

We propose RA-HVM, a region-aware framework built on a Hilbert-ordered Vision Mamba (HO-VMamba) (Fig.~\ref{fig:overview}). The image patches are ordered along a generalized Hilbert curve \cite{gilbert} before the Mamba backbone encodes them, so consecutive tokens are always neighbours in the image. In parallel, a frozen Faster R-CNN detector \cite{ren2015faster} with a ResNet-34 backbone \cite{resnet34} proposes candidate lesion regions, and a Region Enhancement module models the relations between them. The global and regional tokens are fused and passed to a Q-Former \cite{Blip1}, whose output is used as a visual prefix for a GPT-2 decoder \cite{radford2019gpt2}.

The autoregressive pre-training objective and the Q-Former are taken from previous work, as described in the next section. Our contributions are as follows.
\begin{itemize}
\item We introduce Hilbert-ordered autoregressive pre-training for radiographs, which keeps neighbouring patches together in a one-directional scan.
\item We design a detector-guided Region Enhancement pathway and fuse its tokens with the global tokens before the vision--language bridge. No region annotation is needed at generation time.
\item We evaluate the framework on IU X-Ray, MIMIC-CXR and CheXpert Plus. We also test directly whether a generated sentence depends on the image region it describes, and we report the run-to-run variance and the computational cost.
\end{itemize}

\section*{Related work}\label{sec:related}

\subsection*{Radiology report generation}

Early methods combined a convolutional encoder with a recurrent decoder and attention \cite{MRAM}. R2Gen introduced a memory-driven Transformer decoder \cite{I5}. Later work added cross-modal memory \cite{chen2021}, reinforcement learning \cite{R2RL}, a learned knowledge base \cite{M2KT} and stronger visual encoders \cite{ICT,S3-Net,SSVE,dmvf}. More recent systems connect a visual encoder to a large language model \cite{wang2023r2gengpt,wang2026r2gencsr,Minigpt,li2023llavamed,BioGpt,medivlm,SERPENT-VLM}, and DART adds disease-aware alignment with a self-correction step \cite{dart}. Most of these methods describe the image with global features.

\subsection*{Region-guided report generation}

Several methods use regional information to ground the findings. RGRG detects anatomical regions and generates a sentence for each selected region, which requires bounding-box annotations for training \cite{tanida2023interactive}. AlignTransformer aligns visual regions with disease tags \cite{you2021aligntransformer}, PPKED uses prior and posterior knowledge \cite{PPKED}, and ORGAN first predicts an observation plan and then generates the report \cite{hou2023organ}. RA-HVM needs less supervision: it uses a frozen lesion detector and needs no region annotation, disease tag or observation plan at generation time. It also models the relations between the proposed regions.

\subsection*{State-space models and vision--language alignment}

Mamba is a state-space model with selective state updates \cite{gu2023mamba}, and Vision Mamba applies it to sequences of image patches \cite{zhu2024vision}. ARM pre-trains a Mamba backbone by predicting the next cluster of patches in raster order \cite{autoRegressive}, and MambaXray-VL uses this pre-training for chest radiographs \cite{wang2025cxpmrg}. RA-HVM keeps this objective but scans the patches along a generalized Hilbert curve. To connect vision and language, BLIP-2 trains a Q-Former between a frozen image encoder and a frozen language model with contrastive, matching and generation objectives in two phases \cite{Blip1}. We adopt the Q-Former, its objectives and its schedule with three changes. The queries read a fused sequence of global and region tokens instead of a single image grid. The text encoder for the contrastive and matching losses is a frozen ClinicalBERT. The number of queries is increased from 16 to 64 between the two phases. Supplementary Table~S1 online lists what is adopted and what is changed for each component.

\section*{Methods}\label{sec:methods}

\subsection*{Overview}

\begin{figure}[!htbp]
\centering
\includegraphics[width=\textwidth]{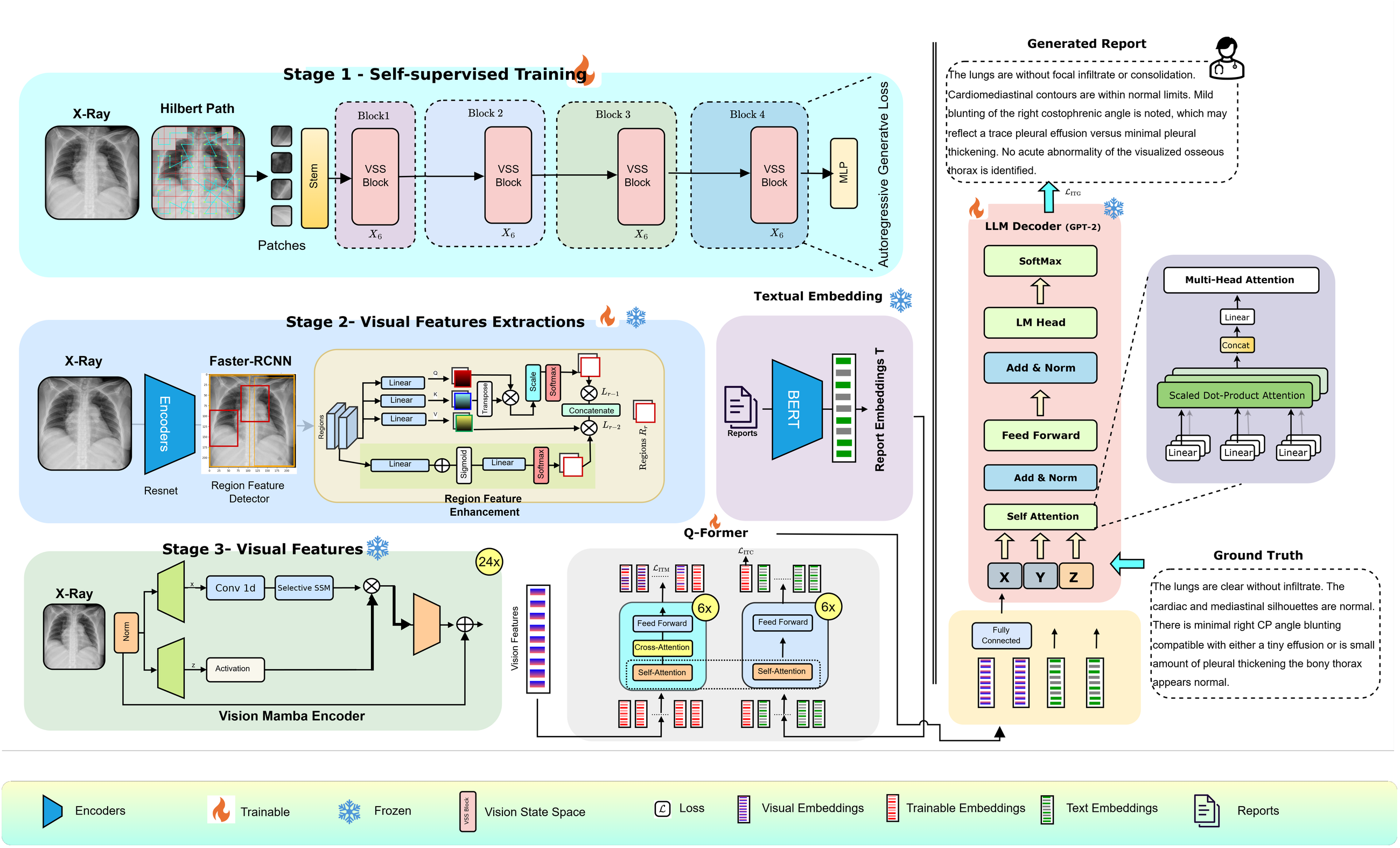}
\caption{\textbf{Overview of the RA-HVM framework.} Stage 1: HO-VMamba is pre-trained with an autoregressive loss. The patches of a chest radiograph are ordered along a generalized Hilbert path and encoded by visual state-space (VSS) blocks. Stage 2: a frozen Faster R-CNN detector proposes candidate regions, and the Region Feature Enhancement module refines the region features. Stage 3: the frozen Vision Mamba encoder extracts global features, which are fused with the regional features and passed to the Q-Former. The Q-Former is trained with image--text contrastive ($\mathcal{L}_{\mathrm{ITC}}$), image--text matching ($\mathcal{L}_{\mathrm{ITM}}$) and image-grounded generation ($\mathcal{L}_{\mathrm{ITG}}$) losses against report embeddings from a frozen text encoder. Its output is projected into the GPT-2 decoder, which generates the report. Flame and snowflake symbols mark trainable and frozen modules.}\label{fig:overview}
\end{figure}

RA-HVM has three stages (Fig.~\ref{fig:overview}). Stage 1 pre-trains HO-VMamba on unlabelled chest radiographs. Stage 2 extracts region tokens with a frozen detector and the Region Enhancement module. Stage 3 fuses the global and region tokens and trains a Q-Former that passes them to a GPT-2 decoder. In Stage 3, only the Q-Former, a linear projection layer and the language-modelling head of GPT-2 are trained.

\subsection*{Hilbert-ordered Vision Mamba and autoregressive pre-training}

An input radiograph $I\in\mathbb{R}^{224\times224\times3}$ is split into $N=196$ non-overlapping patches $p_i\in\mathbb{R}^{16\times16\times3}$ on a $14\times14$ grid. A convolutional layer maps each patch to a token $t_i=\phi(p_i)\in\mathbb{R}^{d}$ ($d=1024$ for HO-VMamba-Large). A Hilbert curve visits every cell of a grid once and always moves to an adjacent cell. The standard curve needs a $2^k\times2^k$ grid, so we use the generalized Hilbert (`gilbert') curve \cite{gilbert}, which works for any rectangular grid and orders all 196 patches without padding. This gives the sequence $T_H=\{t_{\pi_H(1)},\ldots,t_{\pi_H(N)}\}$, where $\pi_H$ is the Hilbert permutation. A contiguous window of this sequence is a compact image region, whereas in raster order it is a strip one patch high.

The backbone is a stack of visual state-space (VSS) blocks \cite{gu2023mamba,zhu2024vision,autoRegressive} without down-sampling, so all blocks work on $N=196$ tokens. HO-VMamba-Large has 24 blocks, which Fig.~\ref{fig:overview} shows as four groups of six. Each block applies a selective state-space model,
\begin{equation}
h_t=\exp(\Delta_t A)\,h_{t-1}+\Delta_t B_t\,x_t,\qquad y_t=C_t\,h_t+D\,x_t,
\label{eq:ssm}
\end{equation}
where $x_t$, $h_t$ and $y_t$ are the input token, the hidden state and the output at position $t$. The step size $\Delta_t$ and the projections $B_t$ and $C_t$ are computed from the input, and the output is gated by a SiLU branch. The cost of a block is linear in the sequence length. As in ARM \cite{autoRegressive} and MambaXray-VL \cite{wang2025cxpmrg}, the sequence is scanned in one direction only, so the representation at position $i$ depends only on tokens $1,\ldots,i$.

HO-VMamba is pre-trained to predict each token from the previous ones. The tokens are continuous embeddings, so we use regression on the next-token embedding:
\begin{equation}
\hat{t}_{i+1}=g_{\Theta}(t_{\le i}),
\label{eq:arpred}
\end{equation}
\begin{equation}
\mathcal{L}_{\mathrm{AR}}=\frac{1}{N-1}\sum_{i=1}^{N-1}\bigl\|\hat{t}_{i+1}-t_{i+1}\bigr\|_2^2,
\label{eq:arloss}
\end{equation}
where $g_{\Theta}$ is the prediction head. Because the scan is one-directional, the model cannot see $t_{i+1}$ when it predicts it. Random token masking is used as regularization.

\subsection*{Regional feature extraction and Region Enhancement}

The regional branch provides localized evidence. It is a Faster R-CNN detector \cite{ren2015faster} with a ResNet-34 backbone \cite{resnet34}, pre-trained on VinDr-CXR \cite{vindxr} to detect thoracic abnormalities and then frozen. For an image $I$, the detector computes backbone features $F_{\mathrm{det}}=f_{\mathrm{ResNet34}}(I)$, and its region proposal network (RPN) generates candidate regions,
\begin{equation}
B=f_{\mathrm{RPN}}(F_{\mathrm{det}}),\qquad B=\{(b_i,s_i)\}_{i=1}^{N_b},
\label{eq:rpn}
\end{equation}
where $b_i=(x_i,y_i,w_i,h_i)$ is a bounding box and $s_i$ its confidence score. After non-maximum suppression, we keep the $m=50$ proposals with the highest scores. Region-of-interest (RoI) pooling gives one descriptor for each region:
\begin{equation}
r_i=\mathrm{RoIPool}(F_{\mathrm{det}},b_i)\in\mathbb{R}^{D},\qquad R=\{r_1,\ldots,r_m\}\in\mathbb{R}^{m\times D}.
\label{eq:roi}
\end{equation}

The Region Enhancement module has two parallel paths. The first path applies multi-head self-attention to $R$ to model the dependencies between regions. For head $j$, with $Q_j=RW_j^{Q}$, $K_j=RW_j^{K}$ and $V_j=RW_j^{V}$,
\begin{equation}
H_j(R)=\mathrm{softmax}\!\left(\frac{Q_jK_j^{\top}}{\sqrt{d_k}}\right)V_j,\qquad R_{\mathrm{rel}}=\mathrm{Concat}(H_1,\ldots,H_h)\,W^{O}.
\label{eq:mhsa}
\end{equation}
The second path refines each region with a residual multilayer perceptron, $R_{\mathrm{trans}}=\mathrm{MLP}(R)+R$. The two outputs are concatenated along the feature dimension:
\begin{equation}
Z_r=R_{\mathrm{rel}}\oplus R_{\mathrm{trans}}\in\mathbb{R}^{m\times2D}.
\label{eq:zr}
\end{equation}

\subsection*{Global feature extraction and fusion}

The pre-trained HO-VMamba is frozen and used as a global feature extractor, with the same patches and Hilbert order as in pre-training and without masking:
\begin{equation}
Z_m=f^{\mathrm{frozen}}_{\mathrm{HO\text{-}VMamba}}(T_H)\in\mathbb{R}^{N\times d}.
\label{eq:zm}
\end{equation}
$Z_m$ and $Z_r$ are token sequences, not pooled vectors. Each is projected linearly to a common width, and the two are concatenated into the fused sequence $Z_v\in\mathbb{R}^{(N+m)\times512}$. Because $m$ is fixed at 50, no padding is needed.

Before fusion, the frozen backbone features are standardized per channel with statistics computed on the training split. Without this step, the features of different radiographs are almost collinear, the cross-attention of the Q-Former collapses, and blanking the whole image no longer changes the likelihood of the report.

\subsection*{Q-Former alignment and report generation}

Following BLIP-2 \cite{Blip1}, a Q-Former connects the frozen visual encoders to the GPT-2 decoder. A set of learnable query tokens $Q$ reads the fused representation $Z_v$ through cross-attention:
\begin{equation}
Q_v=\mathrm{QFormer}(Q,Z_v).
\label{eq:qformer}
\end{equation}
The Q-Former is initialized from BERT-base-uncased \cite{Bert}; its cross-attention layers and queries are initialized randomly. The visual encoders and the ClinicalBERT text encoder \cite{alsentzer2019clinicalbert} are frozen.

As in BLIP-2, three objectives are used. The image--text contrastive loss pulls matched image--report pairs together and pushes mismatched pairs apart,
\begin{equation}
\mathcal{L}_{\mathrm{ITC}}=-\frac{1}{N_B}\sum_{i=1}^{N_B}\log\frac{\exp(\mathrm{sim}(q_i,t_i)/\tau)}{\sum_{j=1}^{N_B}\exp(\mathrm{sim}(q_i,t_j)/\tau)},
\label{eq:itc}
\end{equation}
where $q_i$ and $t_i$ are the visual and textual embeddings of pair $i$, $N_B$ is the batch size and $\tau$ is a learnable temperature. The image--text matching loss classifies whether an image and a report belong together,
\begin{equation}
\mathcal{L}_{\mathrm{ITM}}=-\frac{1}{N_B}\sum_{i=1}^{N_B}\bigl[y_i\log p_i+(1-y_i)\log(1-p_i)\bigr],
\label{eq:itm}
\end{equation}
where $y_i\in\{0,1\}$ is the match label and $p_i$ is the matching probability. $p_i$ is the softmax output of a linear head on the mean-pooled query outputs, with the queries and the report tokens attending to each other in both directions. For each image we sample one hard-negative report, and for each report one hard-negative image, in proportion to their contrastive similarity. If the head does not see the report text, the loss stays at $\ln 2$ and does not help training. The image-grounded generation loss is the token-level cross-entropy with teacher forcing \cite{williams1989learning},
\begin{equation}
\mathcal{L}_{\mathrm{ITG}}=-\frac{1}{T}\sum_{t=1}^{T}\log P(y_t\mid y_{<t},Q_v),
\label{eq:itg}
\end{equation}
where $y_t$ is the target token, $y_{<t}$ are the previous tokens and $T$ is the report length. The total objective uses equal weights, as in BLIP-2:
\begin{equation}
\mathcal{L}=\mathcal{L}_{\mathrm{ITC}}+\mathcal{L}_{\mathrm{ITM}}+\mathcal{L}_{\mathrm{ITG}}.
\label{eq:total}
\end{equation}

For report generation, a linear layer projects $Q_v$ into the embedding space of GPT-2 \cite{radford2019gpt2}, where it is used as a visual prefix. Decoding is standard GPT-2 decoding with this prefix; no memory module is used.

\subsection*{Datasets and preprocessing}

We use three public chest X-ray datasets with paired reports. IU X-Ray \cite{demner2016preparing} has 7,470 images and 3,955 reports. MIMIC-CXR \cite{I1} has 377,110 images and 227,827 reports. CheXpert Plus \cite{chambon2024chexpert} has 223,462 images with reports from 187,711 studies. We generate the \emph{Findings} section. As in R2Gen \cite{I5}, the reports are lower-cased and tokenized, and the Indication, History, Comparison and Impression sections are removed. For IU X-Ray we use the 7:1:2 split of previous work \cite{I5,chen2021,M2KT}, which gives 2,069 training, 296 validation and 590 test studies. This split is released with R2Gen and contains the 2,955 studies that have two images (a frontal and a lateral view). It is made by study. For MIMIC-CXR and CheXpert Plus we use the official splits. All images are resized to $224\times224$ pixels.

\subsection*{Ethics statement}

This study used only public, de-identified datasets. No new data were collected from human participants, and no attempt was made to re-identify any individual. MIMIC-CXR was collected at the Beth Israel Deaconess Medical Center with the approval of its institutional review board, which waived individual informed consent \cite{I1}. IU X-Ray is distributed in de-identified form by the US National Library of Medicine, and CheXpert Plus and VinDr-CXR are released in de-identified form under research data use agreements \cite{chambon2024chexpert,vindxr}. All data were used in accordance with these agreements, and all methods were carried out in accordance with the relevant guidelines and regulations. Additional ethical approval and informed consent were therefore not required.

\subsection*{Training settings}

We report results in two settings. The full-schedule setting is the complete training recipe. It is used for the comparison with published methods and for the component ablation. The controlled setting uses our released implementation on IU X-Ray with a smaller budget. It is used when we need a baseline retrained on the same split, the same scoring pipeline, several seeds or paired statistical tests.

\paragraph{Full-schedule setting.} HO-VMamba-Large is pre-trained on all training-split images for 150 epochs with AdamW \cite{loshchilov2017decoupled} (learning rate $1\times10^{-5}$, weight decay 0.05, batch size 128, cosine decay and 5 warm-up epochs). The Faster R-CNN detector is pre-trained on VinDr-CXR for 50 epochs (AdamW, learning rate $1\times10^{-4}$, batch size 16) and then frozen. On the VinDr-CXR test set it reaches a mean average precision at an intersection-over-union of 0.5 (mAP@0.5) of 0.412 and a recall at 50 proposals of 0.784. The alignment has two phases. In representation learning, only the Q-Former with 16 queries is trained with equation~(\ref{eq:total}) for 25 epochs (AdamW, learning rate $1\times10^{-4}$, weight decay 0.01, $\beta_1=0.9$, $\beta_2=0.999$, cosine schedule and 1,000 warm-up steps). In report generation, the number of queries is increased to 64, and the Q-Former, the projection layer and the language-modelling head of GPT-2 are trained with $\mathcal{L}_{\mathrm{ITG}}$ for 20 epochs (learning rate $1\times10^{-3}$, batch size 36). The maximum decoding lengths are 80, 76 and 90 tokens for IU X-Ray, MIMIC-CXR and CheXpert Plus. Training uses four RTX A5000 graphics processing units (GPUs).

\paragraph{Controlled setting.} We use one RTX A5000 GPU, the HO-VMamba-Base backbone, one image per study, beam search with three beams and the same alignment schedule (25 and 20 epochs). We train two configurations. Configuration A initializes the backbone from the released ARM weights \cite{autoRegressive}, which were pre-trained on ImageNet, and uses a detector with an ImageNet-initialized backbone and no lesion training. Configuration B continues the pre-training of the backbone on the IU X-Ray training images with equation~(\ref{eq:arloss}) and uses a detector trained on ChestX-Det \cite{lian2021chestxdet}. ChestX-Det is an openly licensed lesion dataset; we use it because VinDr-CXR requires credentialed access. This detector reaches an mAP@0.5 of 0.296 and a recall at 50 proposals of 0.713 on the ChestX-Det test split. The comparison with R2Gen uses configuration A, and the grounding test uses both configurations. R2Gen is retrained with its public code on the same split. The seed, region-source and sensitivity runs use a shorter schedule of 12 representation and 10 generation epochs. The ordering runs first repeat Stage-1 pre-training for 6 epochs for each ordering.

\paragraph{Hyper-parameters and model selection.} Most hyper-parameters are taken from previous work and were not searched. The optimizer settings and the equal loss weights follow BLIP-2, and the decoding lengths follow R2Gen. The numbers of queries (16 and 64) were fixed in advance, and the number of proposals $m$ is the only quantity that we studied. Models are selected by the lowest validation loss, and the test split is never used for selection. Supplementary Table~S2 online lists all hyper-parameters.

\subsection*{Evaluation metrics}

Text quality is measured with BLEU \cite{bleu}, METEOR \cite{meter}, ROUGE-L \cite{rouge} and CIDEr \cite{cider}. Clinical content is measured with BERTScore \cite{bertscore}, RadGraph-F1 \cite{jain2021radgraph,delbrouck2022improving}, RaTEScore \cite{zhao2024ratescore} and, in the controlled setting, CheXbert \cite{smit2020chexbert}. RadGraph-F1 measures the agreement on clinical entities and their relations. RaTEScore is entity-aware and robust to synonyms and negation. CheXbert assigns 14 observation labels to each report, so false-positive findings (precision) and omissions (recall) can be separated. We report micro-averages over all 14 labels and over five labels (cardiomegaly, oedema, consolidation, atelectasis and pleural effusion). All systems that we score ourselves use the same pipeline: R2Gen text normalization (lower-casing and removal of punctuation except full stops), the \texttt{pycocoevalcap} implementation of the language metrics, and the \texttt{radgraph}, \texttt{f1chexbert}, \texttt{RaTEScore} and \texttt{bert-score} packages. We also count the distinct reports generated for the test set.

\subsection*{Entity-to-region grounding test}

Saliency maps show where the gradients are large, not whether the text depends on a region. We therefore test this dependence by occlusion. For each IU X-Ray test study, we occlude an anatomical region of the frontal image and measure the change in the teacher-forced negative log-likelihood (NLL) of each sentence of the reference report.

\paragraph{Regions.} The anatomy masks come from the PSPNet segmenter of the TorchXRayVision library \cite{cohen2022torchxrayvision}, which segments 14 structures and was trained independently of RA-HVM. We group the masks into a cardiomediastinal region (heart and mediastinum) and a lung region (left and right lung). A study is excluded from the interaction analysis if the cardiomediastinal mask has fewer than 100 pixels after the lung masks are removed.

\paragraph{Sentence types.} Each reference sentence is labelled as cardiac or lung by keyword matching. Sentences that match neither region or both are excluded. A sentence is normal if it contains a negation or a statement of normality (for example `no', `without', `normal', `clear' or `unremarkable') and abnormal otherwise. For laterality, we use sentences that name a side and, where given, a lung zone.

\paragraph{Occlusion and control.} Occluded pixels are set to the dataset mean. For the interaction analysis, the target is the cardiomediastinal region. The control is the same number of lung pixels, taken as the lung pixels farthest from the centre of the cardiomediastinal region. Both conditions remove the same amount of image, so a difference cannot come from a general sensitivity to image corruption. For laterality, the target is the lung zone named in the sentence and the control is the same zone of the other lung. We also occlude the top-scoring detector box and compare it with a control box of the same size. For each sentence we compute the NLL with the occluded image minus the NLL with the intact image. \dnll{} is this value when the sentence's own region is occluded minus the value when the other region is occluded. The interaction is the sum of the cardiac and lung \dnll{}, which removes any sensitivity to occlusion shared by both regions. As a basic check, we also report the change in NLL when the whole image is blanked.

\subsection*{Statistical analysis}

All tests are two-sided with a significance level of 0.05, and the study is the unit of resampling. To compare two systems, we use a paired bootstrap. The 590 test studies are resampled with replacement, the same indices are used for both systems, and each corpus-level metric is recomputed. We use 1,000 resamples for the language metrics and 2,000 for the clinical metrics. Confidence intervals are the 2.5th and 97.5th percentiles, and the $P$ value is twice the smaller proportion of resampled differences on either side of zero. We use the bootstrap because it makes no assumption about the distribution of corpus-level metrics. In the grounding test, each contrast is a per-study difference, and the values of several sentences of one type are averaged within the study. Confidence intervals come from 5,000 bootstrap resamples of studies, and $P$ values from sign-flip permutation tests with 5,000 random sign assignments. The interaction between region and sentence type in configuration B is the primary contrast. The other contrasts are not adjusted for multiple comparisons. The seed variance is given as the range over three seeds.

\subsection*{Measurement of computational cost}

Parameters are counted for the modules needed at inference. ClinicalBERT (108 million parameters, frozen) is used only in training and is excluded. Floating-point operations (FLOPs) are measured with \texttt{fvcore} for the visual pathway up to the decoder input. Latency and peak memory are measured on one RTX A5000 GPU with a $224\times224$ input and batch size 1, and the end-to-end latency includes beam search with three beams. The released code uses a selective scan written in PyTorch, not the fused kernels of the \texttt{mamba-ssm} package. To estimate how the run time grows with the sequence length, we time the backbone and a self-attention stack of the same depth and width for 196 to 16,384 tokens and fit a power law (four repeats).

\subsection*{Use of large language models}

A large language model (Claude, Anthropic) was used to assist in restructuring the manuscript for the journal format, in editing the language, and in checking the table values and the reference list against the result files and the cited publications. The authors reviewed and edited all text and take full responsibility for the content of this publication.

\subsection*{Code availability}

The implementation of RA-HVM is available at \url{\CODEURL}. It includes the three training stages, the evaluation pipeline, the grounding test, the significance tests, the configuration files of all controlled experiments and the measured outputs behind Tables~\ref{tab:controlled}, \ref{tab:grounding} and \ref{tab:variance}. Because VinDr-CXR requires credentialed access, the released code uses ChestX-Det for detector training, and the configuration files state which detector each run uses.

\section*{Results}\label{sec:results}

Tables~\ref{tab:main}, \ref{tab:semantic} and \ref{tab:ablation} are from the full-schedule setting and Tables~\ref{tab:controlled}, \ref{tab:grounding} and \ref{tab:variance} from the controlled setting. The two settings differ in absolute scores (for example, BLEU-4 on IU X-Ray is 0.231 and 0.156), so results should be compared within one setting.

\subsection*{Comparison with published methods}

Table~\ref{tab:main} compares RA-HVM with published methods. On IU X-Ray, RA-HVM has the highest BLEU-1, BLEU-2, BLEU-4 and CIDEr and ranks first or second on six of the seven metrics. On MIMIC-CXR, it has the highest score on all seven metrics, and on CheXpert Plus it has the highest BLEU-4 and ROUGE-L. It is also higher than the general vision--language models LLaVA-Med, MiniGPT-4 and BiomedGPT on all metrics that they report.

\begin{table}[!htbp]
\centering
\caption{Comparison with published methods (full-schedule setting). B1--B4, BLEU-1 to BLEU-4; M, METEOR; R-L, ROUGE-L; C, CIDEr. Bold, best; underlined, second best; --, not reported. Baseline scores are from the cited papers; the CheXpert Plus scores of R2GenCMN and R2Gen-GPT are from ref.~\cite{wang2026r2gencsr}. $^{\dagger}$Different MIMIC-CXR test split.}\label{tab:main}
\footnotesize
\setlength{\tabcolsep}{6pt}
\begin{tabular}{@{}llccccccc@{}}
\toprule
Dataset & Method & B1 & B2 & B3 & B4 & M & R-L & C \\
\midrule
\multirow{19}{*}{IU X-Ray}
 & MRAM~\cite{MRAM} & 0.464 & \second{0.358} & \best{0.270} & 0.195 & \best{0.274} & 0.366 & -- \\
 & R2Gen~\cite{I5} & 0.470 & 0.304 & 0.219 & 0.165 & 0.187 & 0.371 & -- \\
 & R2GenCMN~\cite{chen2021} & 0.475 & 0.309 & 0.222 & 0.170 & 0.191 & 0.375 & -- \\
 & PPKED~\cite{PPKED} & 0.483 & 0.315 & 0.224 & 0.168 & 0.190 & 0.376 & 0.351 \\
 & AlignTransformer~\cite{you2021aligntransformer} & 0.484 & 0.313 & 0.225 & 0.173 & 0.204 & 0.379 & -- \\
 & R2RL~\cite{R2RL} & 0.494 & 0.321 & 0.235 & 0.181 & 0.201 & 0.384 & -- \\
 & ICT~\cite{ICT} & 0.503 & 0.341 & 0.246 & 0.186 & 0.208 & 0.390 & -- \\
 & S3-Net~\cite{S3-Net} & 0.499 & 0.334 & 0.246 & 0.172 & 0.206 & 0.401 & -- \\
 & M2KT~\cite{M2KT} & 0.497 & 0.319 & 0.230 & 0.174 & -- & 0.399 & 0.407 \\
 & ORGAN~\cite{hou2023organ} & 0.510 & 0.346 & 0.255 & 0.195 & 0.205 & 0.399 & -- \\
 & LLaVA-Med~\cite{li2023llavamed} & 0.528 & 0.346 & 0.237 & 0.186 & -- & 0.422 & -- \\
 & SSVE~\cite{SSVE} & 0.492 & 0.321 & 0.233 & 0.180 & 0.203 & 0.379 & -- \\
 & MiniGPT-4~\cite{Minigpt} & 0.494 & 0.329 & 0.220 & 0.179 & -- & 0.390 & -- \\
 & BiomedGPT~\cite{BioGpt} & 0.516 & 0.343 & 0.233 & 0.183 & -- & 0.403 & -- \\
 & SERPENT-VLM~\cite{SERPENT-VLM} & \second{0.547} & 0.356 & 0.242 & 0.190 & -- & \best{0.452} & -- \\
 & DART~\cite{dart} & 0.486 & 0.348 & \second{0.265} & \second{0.208} & 0.205 & 0.411 & -- \\
 & MediVLM~\cite{medivlm} & 0.471 & 0.296 & 0.231 & 0.170 & 0.194 & 0.375 & -- \\
 & DMVF~\cite{dmvf} & 0.518 & 0.349 & 0.252 & 0.190 & 0.215 & 0.398 & \second{0.411} \\
 & RA-HVM (ours) & \best{0.561} & \best{0.359} & 0.261 & \best{0.231} & \second{0.229} & \second{0.451} & \best{0.454} \\
\midrule
\multirow{14}{*}{MIMIC-CXR}
 & MRAM~\cite{MRAM} & 0.310 & 0.198 & 0.126 & 0.094 & 0.119 & 0.257 & -- \\
 & R2Gen~\cite{I5} & 0.353 & 0.218 & 0.145 & 0.103 & 0.142 & 0.277 & -- \\
 & R2GenCMN~\cite{chen2021} & 0.353 & 0.218 & 0.148 & 0.106 & 0.142 & 0.278 & -- \\
 & PPKED~\cite{PPKED} & 0.360 & 0.224 & 0.149 & 0.106 & 0.149 & 0.284 & \second{0.237} \\
 & AlignTransformer$^{\dagger}$~\cite{you2021aligntransformer} & 0.378 & 0.235 & 0.156 & 0.112 & -- & 0.283 & -- \\
 & R2RL~\cite{R2RL} & 0.381 & 0.232 & 0.155 & 0.109 & 0.151 & 0.287 & -- \\
 & ICT~\cite{ICT} & 0.376 & 0.233 & 0.157 & 0.113 & 0.144 & 0.276 & -- \\
 & S3-Net~\cite{S3-Net} & 0.358 & 0.239 & 0.158 & \second{0.125} & 0.154 & 0.291 & -- \\
 & M2KT~\cite{M2KT} & 0.386 & 0.237 & 0.157 & 0.111 & -- & 0.274 & 0.111 \\
 & ORGAN~\cite{hou2023organ} & \second{0.407} & \second{0.256} & \second{0.172} & 0.123 & \second{0.162} & 0.293 & -- \\
 & SSVE~\cite{SSVE} & 0.373 & 0.230 & 0.161 & 0.112 & \second{0.162} & \second{0.297} & -- \\
 & MediVLM~\cite{medivlm} & 0.377 & 0.246 & 0.158 & 0.123 & 0.149 & 0.293 & -- \\
 & DMVF~\cite{dmvf} & 0.396 & 0.245 & 0.162 & 0.116 & 0.154 & 0.289 & 0.116 \\
 & RA-HVM (ours) & \best{0.481} & \best{0.287} & \best{0.198} & \best{0.129} & \best{0.184} & \best{0.298} & \best{0.359} \\
\midrule
\multirow{5}{*}{CheXpert Plus}
 & R2GenCMN~\cite{chen2021} & -- & -- & -- & 0.095 & 0.142 & 0.262 & -- \\
 & R2Gen-GPT~\cite{wang2023r2gengpt} & -- & -- & -- & 0.102 & 0.157 & 0.267 & \second{0.179} \\
 & R2GenCSR~\cite{wang2026r2gencsr} & -- & -- & -- & 0.103 & \best{0.163} & 0.272 & \best{0.193} \\
 & MambaXray-VL~\cite{wang2025cxpmrg} & -- & -- & -- & \second{0.112} & 0.157 & \second{0.276} & 0.139 \\
 & RA-HVM (ours) & 0.431 & 0.213 & 0.158 & \best{0.118} & \second{0.161} & \best{0.278} & 0.142 \\
\botrule
\end{tabular}
\end{table}

\subsection*{Qualitative examples}

\begin{figure}[!htbp]
\centering
\includegraphics[width=\textwidth]{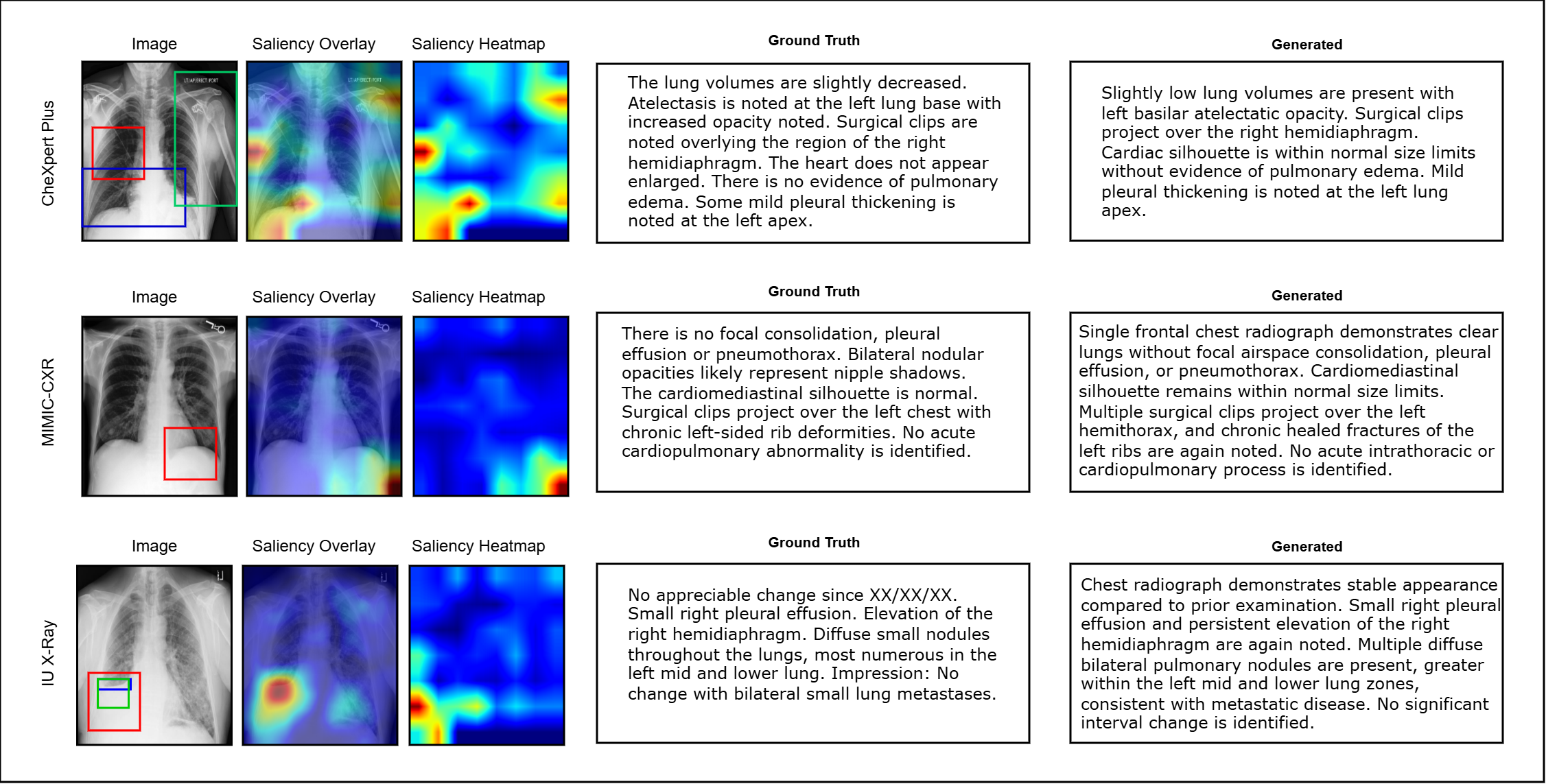}
\caption{\textbf{Examples of generated reports.} One study from each of CheXpert Plus, MIMIC-CXR and IU X-Ray (rows). From left to right: input radiograph, saliency overlay, saliency heat map, reference report (`Ground Truth') and report generated by RA-HVM. The coloured boxes on the input radiographs mark regions proposed by the detector. The overlays are an illustration and not evidence of grounding. The occlusion test in Table~\ref{tab:grounding} measures the dependence on image regions.}\label{fig:qualitative}
\end{figure}

Figure~\ref{fig:qualitative} shows one example from each dataset. In the CheXpert Plus example, the generated report covers the main findings of the reference report, including the low lung volumes, the atelectasis at the left base, the surgical clips and the pleural thickening at the left apex. In the IU X-Ray example, it reports the small right pleural effusion, the elevated right hemidiaphragm and the diffuse nodules. In the MIMIC-CXR example, it describes the clear lungs, the surgical clips and the chronic rib changes on the left. The saliency overlays are an illustration; the grounding test below measures the dependence on image regions.

\subsection*{Semantic and clinical evaluation}

Word-overlap metrics can stay high when the wrong findings are named, so we also evaluate the clinical content. On IU X-Ray (Table~\ref{tab:semantic}), RA-HVM has the highest BERTScore and RadGraph-F1, and its RaTEScore is close to the highest. The baseline scores come from different scoring pipelines, so small differences should be read with caution.

\begin{table}[!htbp]
\centering
\caption{Semantic and clinical metrics on IU X-Ray (full-schedule setting). Baseline scores are from the original papers and ReXrank~\cite{rexrank}. Bold, best; underlined, second best.}\label{tab:semantic}
\small
\begin{tabular}{@{}lccc@{}}
\toprule
Method & BERTScore & RadGraph-F1 & RaTEScore \\
\midrule
R2Gen~\cite{I5} & 0.487 & 0.251 & 0.603 \\
X-RGen~\cite{chen2024xgen} & 0.523 & 0.387 & 0.686 \\
R2GenCMN~\cite{chen2021} & 0.509 & 0.281 & 0.603 \\
HistGen~\cite{guo2024histgen} & 0.466 & 0.205 & 0.559 \\
R2RL~\cite{R2RL} & 0.331 & 0.228 & 0.389 \\
RGRG~\cite{tanida2023interactive} & 0.437 & 0.223 & 0.620 \\
VLCI~\cite{chen2023vlci} & 0.455 & 0.288 & 0.679 \\
RadFM~\cite{wu2023radfm} & 0.459 & 0.230 & 0.627 \\
RaDialog~\cite{pellegrini2023radialog} & 0.444 & 0.205 & 0.586 \\
CvT2DistilGPT2~\cite{nicolson2023cvt2distilgpt2} & 0.482 & 0.265 & 0.620 \\
MediVLM~\cite{medivlm} & \second{0.616} & \second{0.406} & \best{0.722} \\
RA-HVM (ours) & \best{0.642} & \best{0.417} & \second{0.719} \\
\botrule
\end{tabular}
\end{table}

For a comparison that can be tested statistically, we retrained R2Gen on our IU X-Ray split and scored both systems with the same pipeline (Table~\ref{tab:controlled}). RA-HVM improves RadGraph-F1 by 0.059 (95\% confidence interval (CI) 0.042 to 0.077; $P<0.001$, paired bootstrap) and the micro-averaged CheXbert precision and recall over 14 labels by 0.233 and 0.273 (both $P<0.001$). BLEU-1, BLEU-4 and ROUGE-L are also higher. The 14-label average is dominated by the `No Finding' label.

\begin{table}[!htbp]
\centering
\caption{RA-HVM and R2Gen retrained on the same IU X-Ray split (controlled setting; $n=590$ test studies). Brackets, 95\% CI from a paired bootstrap; $P$, two-sided. Bold, $P<0.05$.}\label{tab:controlled}
\small
\begin{tabular}{@{}lcccc@{}}
\toprule
Metric & RA-HVM & R2Gen & Paired difference [95\% CI] & $P$ \\
\midrule
BLEU-1 & \best{0.459} & 0.367 & $+0.093$ [$+0.070$, $+0.115$] & $<0.002$ \\
BLEU-4 & \best{0.156} & 0.116 & $+0.040$ [$+0.020$, $+0.060$] & $<0.002$ \\
ROUGE-L & \best{0.352} & 0.332 & $+0.019$ [$+0.004$, $+0.034$] & $0.006$ \\
CIDEr & 0.415 & 0.489 & $-0.074$ [$-0.238$, $+0.073$] & $0.34$ \\
\midrule
RadGraph-F1 & \best{0.359} & 0.300 & $+0.059$ [$+0.042$, $+0.077$] & $<0.001$ \\
CheXbert-14 micro-precision & \best{0.535} & 0.303 & $+0.233$ [$+0.190$, $+0.275$] & $<0.001$ \\
CheXbert-14 micro-recall & \best{0.543} & 0.270 & $+0.273$ [$+0.227$, $+0.319$] & $<0.001$ \\
CheXbert-14 micro-F1 & \best{0.539} & 0.285 & $+0.254$ [$+0.211$, $+0.296$] & $<0.001$ \\
CheXbert-5 micro-F1 & 0.030 & 0.051 & $-0.021$ [$-0.078$, $+0.039$] & $0.49$ \\
RaTEScore & 0.673 & 0.601 & not tested & -- \\
BERTScore & 0.893 & 0.881 & not tested & -- \\
\midrule
Distinct generated reports & 47 & 57 & -- & -- \\
\botrule
\end{tabular}
\footnotetext{$P<0.002$ and $P<0.001$ are the smallest values resolvable with 1,000 (language) and 2,000 (clinical) resamples. BERTScore uses RoBERTa-large without rescaling. CheXbert-5: cardiomegaly, oedema, consolidation, atelectasis and pleural effusion.}
\end{table}

\subsection*{Entity-to-region grounding}

Table~\ref{tab:grounding} gives the results of the occlusion test. In configuration B, the full design with chest X-ray pre-training and a lesion-trained detector, the interaction between the occluded region and the sentence type is positive (\dnll{} $=0.007$, 95\% CI 0.003 to 0.011; $P=0.003$, sign-flip permutation test; $n=501$ studies): sentences about the lungs depend more on the lung pixels, and sentences about the heart and mediastinum depend more on the cardiomediastinal pixels. The effect is clearest for abnormal cardiac findings such as an enlarged heart or a tortuous aorta (0.035, 95\% CI 0.020 to 0.053; $P<0.001$; $n=62$), for which the likelihood got worse in 76\% of the studies. In configuration A the interaction is absent (0.001; $P=0.57$), so the region-specific dependence appears with the full design. The other contrasts are listed in Table~\ref{tab:grounding}.

\begin{table}[!htbp]
\centering
\caption{Entity-to-region grounding by size-matched occlusion on IU X-Ray (controlled setting). \dnll{}, increase in the negative log-likelihood of a sentence when its own region is occluded minus that for a size-matched control region; first row of each block, whole image blanked. $n$, studies; CI, 95\% bootstrap interval; $P$, two-sided sign-flip permutation test.}\label{tab:grounding}
\small
\begin{tabular}{@{}lcccc@{}}
\toprule
Contrast & $n$ & \dnll{} & 95\% CI & $P$ \\
\midrule
\multicolumn{5}{@{}l}{\textit{Configuration A}} \\
Whole image blanked & 587 & $+0.069$ & [$+0.063$, $+0.075$] & $<0.001$ \\
Region $\times$ sentence interaction & 501 & $+0.001$ & [$-0.004$, $+0.007$] & $0.57$ \\
Lung sentences & 503 & $+0.006$ & [$+0.003$, $+0.009$] & $<0.001$ \\
Cardiac sentences, all & 503 & $-0.005$ & [$-0.009$, $-0.000$] & $0.047$ \\
Abnormal cardiac findings & 62 & $+0.025$ & [$+0.007$, $+0.045$] & $0.014$ \\
Abnormal lung findings & 116 & $-0.012$ & [$-0.019$, $-0.005$] & $0.001$ \\
Laterality (same versus opposite side) & 102 & $-0.003$ & [$-0.015$, $+0.010$] & $0.63$ \\
\midrule
\multicolumn{5}{@{}l}{\textit{Configuration B}} \\
Whole image blanked & 587 & $+0.008$ & [$+0.005$, $+0.011$] & $<0.001$ \\
Region $\times$ sentence interaction & 501 & $+0.007$ & [$+0.003$, $+0.011$] & $0.003$ \\
Lung sentences & 503 & $+0.006$ & [$+0.003$, $+0.009$] & $<0.001$ \\
Cardiac sentences, all & 503 & $+0.001$ & [$-0.003$, $+0.004$] & $0.75$ \\
Abnormal cardiac findings & 62 & $+0.035$ & [$+0.020$, $+0.053$] & $<0.001$ \\
Abnormal lung findings & 116 & $-0.009$ & [$-0.014$, $-0.004$] & $<0.001$ \\
Laterality (same versus opposite side) & 102 & $+0.002$ & [$-0.011$, $+0.016$] & $0.75$ \\
\botrule
\end{tabular}
\footnotetext{A: ImageNet-initialized backbone, detector without lesion training. B: Stage-1 chest X-ray pre-training, lesion-trained detector. Bonferroni threshold for seven contrasts: 0.007.}
\end{table}

\subsection*{Ablation study and run-to-run variance}

\paragraph{Component ablation.} Table~\ref{tab:ablation} removes one component at a time in the full-schedule setting. Every removal lowers all four metrics on all three datasets, and on IU X-Ray the largest drops come from removing the Q-Former and the regional branch.

\begin{table}[!htbp]
\centering
\caption{Component ablation (full-schedule setting, single runs). w/o, without; B4, BLEU-4; M, METEOR; R-L, ROUGE-L; C, CIDEr.}\label{tab:ablation}
\footnotesize
\setlength{\tabcolsep}{5pt}
\begin{tabular}{@{}lcccccccccccc@{}}
\toprule
 & \multicolumn{4}{c}{IU X-Ray} & \multicolumn{4}{c}{MIMIC-CXR} & \multicolumn{4}{c}{CheXpert Plus} \\
\cmidrule(lr){2-5}\cmidrule(lr){6-9}\cmidrule(lr){10-13}
Variant & B4 & M & R-L & C & B4 & M & R-L & C & B4 & M & R-L & C \\
\midrule
Full model & 0.231 & 0.229 & 0.451 & 0.454 & 0.129 & 0.184 & 0.298 & 0.359 & 0.118 & 0.161 & 0.278 & 0.142 \\
w/o Hilbert ordering & 0.181 & 0.207 & 0.389 & 0.394 & 0.109 & 0.148 & 0.280 & 0.107 & 0.104 & 0.150 & 0.267 & 0.128 \\
w/o autoregressive pre-training & 0.176 & 0.204 & 0.383 & 0.382 & 0.105 & 0.145 & 0.276 & 0.101 & 0.100 & 0.146 & 0.261 & 0.121 \\
w/o regional branch & 0.171 & 0.199 & 0.376 & 0.361 & 0.101 & 0.141 & 0.270 & 0.094 & 0.097 & 0.141 & 0.254 & 0.115 \\
w/o Region Enhancement & 0.180 & 0.206 & 0.386 & 0.389 & 0.108 & 0.147 & 0.278 & 0.105 & 0.103 & 0.149 & 0.265 & 0.126 \\
w/o Q-Former & 0.164 & 0.192 & 0.364 & 0.337 & 0.095 & 0.135 & 0.258 & 0.083 & 0.090 & 0.132 & 0.241 & 0.101 \\
\botrule
\end{tabular}
\end{table}

\paragraph{Run-to-run variance.} In the controlled setting (Table~\ref{tab:variance}), three seeds of the same configuration differ by up to 0.037 in BLEU-4, and the regional variants stay within this range. In the full-schedule setting, the scores decrease gradually when the detector is trained with less data, and random proposals give the lowest scores (Supplementary Table~S3 online). The occlusion test gives the more direct evidence that regional information is used.

\begin{table}[!htbp]
\centering
\caption{Seeds, region source, hyper-parameters and patch ordering on IU X-Ray (controlled setting). Val.\ loss, validation generation loss; B4, BLEU-4; C, CIDEr; RG-F1, RadGraph-F1; Distinct, distinct reports for the 590 test studies. Seed 2 is the reference for the region-source, proposal and loss-weight rows; loss weights scale the contrastive and matching losses.}\label{tab:variance}
\small
\begin{tabular}{@{}lccccc@{}}
\toprule
Setting & Val.\ loss & B4 & C & RG-F1 & Distinct \\
\midrule
\multicolumn{6}{@{}l}{\textit{Seeds}} \\
Seed 1 & 1.3313 & 0.109 & 0.103 & 0.345 & 40 \\
Seed 2 & 1.3354 & 0.125 & 0.225 & 0.333 & 39 \\
Seed 3 & 1.3522 & 0.088 & 0.033 & 0.319 & 1 \\
\midrule
\multicolumn{6}{@{}l}{\textit{Region source}} \\
Saliency-peak proposals & 1.3446 & 0.118 & 0.262 & 0.324 & 33 \\
Random boxes & 1.3363 & 0.118 & 0.181 & 0.345 & 48 \\
No regional branch & 1.3503 & 0.135 & 0.287 & 0.364 & 23 \\
No Region Enhancement & 1.3374 & 0.115 & 0.189 & 0.332 & 25 \\
\midrule
\multicolumn{6}{@{}l}{\textit{Number of proposals}} \\
$m=25$ & 1.3331 & 0.144 & 0.323 & 0.338 & 37 \\
$m=50$ (seed 2) & 1.3354 & 0.125 & 0.225 & 0.333 & 39 \\
$m=100$ & 1.3456 & 0.109 & 0.141 & 0.343 & 27 \\
\midrule
\multicolumn{6}{@{}l}{\textit{Loss weights}} \\
$\times0.5$ & 1.3416 & 0.121 & 0.217 & 0.335 & 52 \\
$\times2$ & 1.3413 & 0.102 & 0.106 & 0.338 & 51 \\
\midrule
\multicolumn{6}{@{}l}{\textit{Patch ordering}} \\
Hilbert & 1.3413 & 0.144 & 0.339 & 0.323 & 4 \\
Raster & 1.3339 & 0.141 & 0.349 & 0.345 & 10 \\
Z-order & 1.3417 & 0.095 & 0.043 & 0.323 & 5 \\
Random & 1.3502 & 0.089 & 0.036 & 0.320 & 2 \\
\botrule
\end{tabular}
\end{table}

\paragraph{Number of proposals and loss weights.} In the controlled setting, changing the number of proposals $m$ or the weights of the alignment losses changes BLEU-4 by less than the seed range (Table~\ref{tab:variance}). In the full-schedule setting, $m=50$ gave the best scores (Supplementary Table~S4 online), and we regard $m$ as a trade-off between coverage and cost.

\paragraph{Patch ordering.} The Hilbert order keeps neighbouring patches together without any training. On the $14\times14$ grid, consecutive Hilbert tokens are always adjacent (mean step of 1.000 patches, compared with 1.867 for raster and Z-order), and a window of 16 consecutive tokens spans a diameter of 5.8 patches, compared with 7.4 for Z-order and 14.0 for raster (Supplementary Table~S5 online). This matters because a one-directional scan summarizes a contiguous part of the sequence.

We also repeated Stage-1 pre-training for each ordering in the controlled setting (Table~\ref{tab:variance}). Hilbert and raster order give the highest scores, and Z-order and random order are clearly lower.

In the full-schedule setting, the model without Hilbert ordering is lower on all metrics (Table~\ref{tab:ablation} and Supplementary Table~S4 online), although there the order at fine-tuning differs from the order used in pre-training. A raster-scan VMamba backbone reaches a BLEU-4 of 0.226 on IU X-Ray, compared with 0.231 for the Hilbert-ordered model. In linear probing of the frozen encoder on CheXpert Plus, the macro-averaged area under the receiver operating characteristic curve is 0.867 with Hilbert-ordered pre-training, 0.841 with Z-order, 0.835 with raster order and 0.812 with ImageNet initialization.

\paragraph{Decoder and backbone.} In the full-schedule setting, GPT-2 with only its language-modelling head trained gives the best results (BLEU-4 of 0.231 on IU X-Ray). It is ahead of a frozen GPT-2, BioGPT and BioMedLM (Supplementary Table~S6 online), Flan-T5-base (0.218), LLaMA-3.2-1B (0.224) and a Transformer decoder trained from scratch (0.203), and replacing the visual backbone by ViT-B/16 (0.212) or Swin-T (0.219) also lowers BLEU-4. With limited training data, it helps to keep the pretrained language model largely unchanged.

\subsection*{Computational cost}

With the Base backbone, RA-HVM has 375.9 million parameters at inference and needs 47.6 GFLOPs for the visual pathway, and a complete report with a beam size of 3 takes 662 ms on one RTX A5000 (Supplementary Table~S7 online). The run time of the state-space backbone grows almost linearly with the sequence length (fitted exponent $0.92\pm0.02$, compared with $1.31\pm0.05$ for self-attention of the same depth and width). With the PyTorch scan, the absolute run time was not lower than that of optimized self-attention.

\section*{Discussion}\label{sec:discussion}

On three benchmarks, RA-HVM has the best score among the compared methods on most language metrics, and on IU X-Ray it has the highest BERTScore and RadGraph-F1. In controlled experiments, it agrees better with the reference reports than a baseline retrained on the same split, both on clinical entities and relations and on the 14 CheXbert labels, and the generated text depends on the anatomical region that a sentence describes when the backbone and the detector have radiograph-specific training.

This study has limitations. The benchmark comparison and the statistical tests come from two settings with different absolute scores, and the full-schedule ablations are single runs. CIDEr was not higher than that of the retrained baseline, and recall on the five key pathologies was low for both systems. Grounding was clear for cardiomediastinal abnormalities but not for laterality or abnormal lung findings. Clinical metrics were computed only on IU X-Ray, the two-branch design needs more computation than a single-stream baseline, and the generated reports were not assessed by radiologists. Because IU X-Ray is small, we suggest reporting the seed variance and the number of distinct generated reports together with the usual metrics.

\section*{Conclusion}\label{sec:conclusion}

We proposed RA-HVM, which combines a Hilbert-ordered Vision Mamba backbone, a detector-guided Region Enhancement pathway and a Q-Former bridge to a GPT-2 decoder for chest X-ray report generation. On three datasets, it has the best score among the compared methods on most language metrics, and it agrees better with the reference reports than a retrained baseline on clinical entities and disease labels. The generated text depends on the image region it describes, most clearly for cardiac abnormalities. In future work, we will improve the grounding of laterality, repeat the ablations with several seeds at full scale, extend the clinical evaluation to MIMIC-CXR and CheXpert Plus, and add a reader study with radiologists.

\section*{Data availability}

All datasets analysed in this study are available from third parties. IU X-Ray is publicly available from the Open-i service of the US National Library of Medicine (\url{https://openi.nlm.nih.gov}). MIMIC-CXR is available from PhysioNet (\url{https://physionet.org/content/mimic-cxr/}) to credentialed users who sign its data use agreement. CheXpert Plus is available from the Stanford Center for Artificial Intelligence in Medicine and Imaging (\url{https://aimi.stanford.edu/datasets/chexpert-plus}) under its research use agreement. VinDr-CXR is available from PhysioNet (\url{https://physionet.org/content/vindr-cxr/}) to credentialed users, and ChestX-Det is available at \url{https://github.com/Deepwise-AILab/ChestX-Det-Dataset}. No new datasets were generated. The outputs measured in the controlled experiments are available in the code repository (see Code availability).

\backmatter

\section*{Acknowledgements}
This work was supported by the Institute of Information \& Communications Technology Planning \& Evaluation (IITP)-Innovative Human Resource Development for Local Intellectualization program grant funded by the Korea government (MSIT) (IITP-2024-RS-2024-00436773).

\section*{Author contributions}
K.Z. developed the model and the code, carried out the experiments and wrote the manuscript. M.A.I.M. and R.I.S. helped with the writing of the manuscript and with obtaining the datasets. H.-C.K. supervised the work. All authors reviewed the manuscript.

\section*{Additional information}
\textbf{Competing interests.} The authors declare no competing interests.

\end{document}